\pdfoutput=1

\documentclass[11pt]{article}
\PassOptionsToPackage{hyphens}{url}

\usepackage{acl}

\usepackage{times}
\usepackage{latexsym}
\usepackage{graphicx}
\usepackage{tabularx}

\usepackage[T1]{fontenc}

\usepackage[utf8]{inputenc}
\usepackage{microtype}

\usepackage{tipa} 

\title{Speech-to-Text Translation for Swahili}
  
\author{Tianran Liu \and Yige Chen \and Xinyi Vicky Xiang \\
        University of Washington \\
        \texttt{\{tianranl, yigechen, xinyix7\}@uw.edu} }

\begin{document}
\maketitle



\section{Introduction}
In this study, we analyze speech-to-text translation systems for Swahili, a low-resource language. The paper focuses on a resource-scarce setting and investigates how speech translation from Swahili to English is performed using cascaded systems. The task consists of the following three stages: Automatic Speech Recognition (ASR), Machine Translation (MT), and Speech Translation (ST). We report both the Character Error Rate (CER) and Word Error Rate (WER) for the ASR models we employed, namely a pretrained Wav2vec2.0 model and two models from Google Cloud embedded Speech-to-Text API, and report the BLEU scores of the cascaded systems in correspondence with the ASR models above and the MT model in \newcite{fan2021beyond}. The systems are evaluated on the parallel dataset presented in \citep{DBLP:conf/iwslt/2021}. We further discuss our findings and concerns regarding the system outputs, as well as the reason we choose the systems presented in the paper to process low-resource languages. 
\section{Related Work}

\subsection{The Swahili Language}

Swahili is a Bantu language spoken mainly in Tanzania. Among all the variants of Swahili, Coastal Swahili is the most commonly spoken variant in Tanzania and all over the world, and is also the variant we focus on in this study\footnote{Since Coastal Swahili is the commonly spoken variant, and the term ``Swahili'' refers to Coastal Swahili in \citet{ethnologue-all}, unless specifically stated otherwise, ``Swahili'' refers to Coastal Swahili in this paper as well. Another commonly spoken variant is Congolese Swahili in Democratic Republic of the Congo, but it is not recognized as the standard variant of the Swahili language.}. It has about 71,416,500 users across the world (16,056,500 L1 speakers and 55,360,000 L2 speakers), and is the de facto national language of Tanzania \citep{ethnologue-all}. The Swahili language is native to the Swahili people inhabiting the east coast of Tanzania, but has become a lingua franca of several parts of Africa nowadays. 

Swahili is not considered to be an endangered language \citep{ethnologue-all} given the large population speaking the language as well as its institutional status. Still, it is a low-resource language in the fields of both linguistics and natural language processing, in that the resources and corpora of Swahili, both in speech and text forms, are very limited. Parallel corpora (either speech or text corpora) of good quality are even rarer, which continues to challenge the field of speech translation. 

The Swahili language possesses several properties that make the language an ideal candidate for our study of speech translation. Unlike most Bantu languages, Swahili is not tonal \citep{contini-morava-swahili}, therefore making it easier for the speech translation systems to process the language. The language is written in the Latin alphabet, and has a considerable number of loanwords from Arabic and English \citep{swahili-history-book}, suggesting shared lexemes between Swahili and English, the target language in this study\footnote{For a detailed introduction to the data in both the source language and the target language for this study, see Section \ref{sec-data}.}. 

\subsection{Speech Translation}

While the field of speech translation is relatively new, it has experienced several shifts along with the development of natural language processing \citep{sperber-paulik-2020-speech}. The initial approaches centered around using cascaded speech translation systems , such as in \citet{waibel-etal-janus} and \citet{sumita-etal-2007-nict}. The cascaded system consists of a speech recognition model from the speech data of the source language to the texts of the source language, and a machine translation model that translates texts from the source language to the target language. Although the cascaded speech translation system is able to make use of both the state-of-the-art ASR and MT models available and is interpretable, the defects are that the error surfaces of the ASR model and the MT model may not compose well, and it is impossible to build the speech translation system if the source language has no written form \citep{https://doi.org/10.48550/arxiv.1703.08581}.

To counter the problems of the cascaded systems, attempts have been made trying to build end-to-end systems that do not rely on separate models that produce intermediate texts in the source language, but instead generate outputs directly \citep{duong-etal-2016-attentional,https://doi.org/10.48550/arxiv.1703.08581}. The end-to-end models are usually realized using the encoder-decoder architecture with attention, which was boosted by recent findings in the field of text processing \citep{DBLP:journals/corr/BahdanauCB14,NIPS2017_3f5ee243}. While the end-to-end models have achieved state-of-the-art performances in several speech translation tasks recently, the shortcoming of this seemingly ideal approach is that it relies on parallel corpora containing the audio in the source language and the translated texts in the target language, and it is difficult to leverage either the existing models or the resources of both ASR and MT. 

\subsection{Speech Technology for Low-resource or Endangered Languages}

Ways of using various speech technologies to process low-resource or endangered languages have been studied, such as \citet{saltzman-2017-jejueo} on building an online multimedia database for the Jejueo language, \citet{solano-etal-2018-development} on developing speech processing tools to help document and revitalize Cook Islands Māori, and \citet{sym11020179} on Tujia speech recognition using a transfer learning approach. However, seldom do researchers investigate how speech translation may help preserve or document low-resource or endangered languages. \citet{bird-chiang-2012-machine} suggests a workflow for language documentation using machine translation, but the speech-to-text processing is still handled by humans. The lack of utilization of the speech translation techniques for low-resource and endangered languages motivated us to investigate existing speech translation models in order to understand their problems and therefore the reason they are seldom used for language documentation and revitalization. 

\section{Methods}
\subsection{Data}\label{sec-data}
The development data allowed under the constrained condition consist of the dev set from
the International Conference on Spoken Language Translation (IWSLT) in 2021 \cite{DBLP:conf/iwslt/2021}, specifically from the Low-Resource Speech Translation Task. The source data consists of translated speech samples for each pair of corresponding Swahili and English texts, along with ground truth labeled data, all in very constrained quantity. 

Within the IterableDataset class in source code, we split the IWSLT data into train set and validation set. The training data were derived from the minikits that the Translators without Borders had released for Congolese and Coastal Swahili text translation, which included sentence-level translations between Coastal Swahili and English, and that of Congolese Swahili and French. Each language pair includes a train set and development set, within each set, there are both texts and audio data. For each type of language pairs, the training set includes voices from 6 speakers (3 male and 3 female). The collection was carried out using mobile phones, as opposed to clean studio settings, to better match the real-world use-case scenarios the shared task targets at. The development and test data are derived from the TICO-19 dataset, which is a multi-parallel evaluation benchmark on the COVID-19 domain in more than 33 languages.

For the Congolese Swahili and French language pair, there are 5,000 audio sessions in the train set, with corresponding duration, offset and speaker\_id stored in .yaml files under texts data. Respectively, the 5,000 Swahili and 5,000 French text data are saved in separate train files. The dev set for Congolese Swahili and French contains 868 utterances from 2 speakers (1 Male, 1 Female) and 2124 in the test set for 6 (3 Male, 3 Female) speakers. These result in a total of 5.66 GB of data.

As for Coastal Swahili and English, these data follow a similar structure as the other language pair. This language pair contains only 4599 utterances in the train set, 868 utterances in the dev set from 2 speakers (1 Male, 1 Female) and 1063 in the test set from 3 speakers (2 Male, 1 Female). These result in 2.53 GB of data.

The training data from both pairs cover a range of topics from politics, greetings, sports, animals with varying tones, lengths and emotions. The valid set are excerpts, or more accurately, snippets from news articles with coverage in sports, politics and pandemic related distinct sentences each repeated twice.

\subsection{Automatic Speech Recognition (ASR)}
There are two ASR models tested for Swahili. One is XLSR-53 \cite{conneau2020unsupervised} fine-tuned on Swahili data, and the other is Google Cloud Speech-to-Text API\footnote{\url{https://cloud.google.com/speech-to-text}}. 
\subsubsection{Wav2vec2.0-XLSR-53}
\begin{figure*}[h]
 \begin{centering}
    \includegraphics[width=0.7\textwidth]{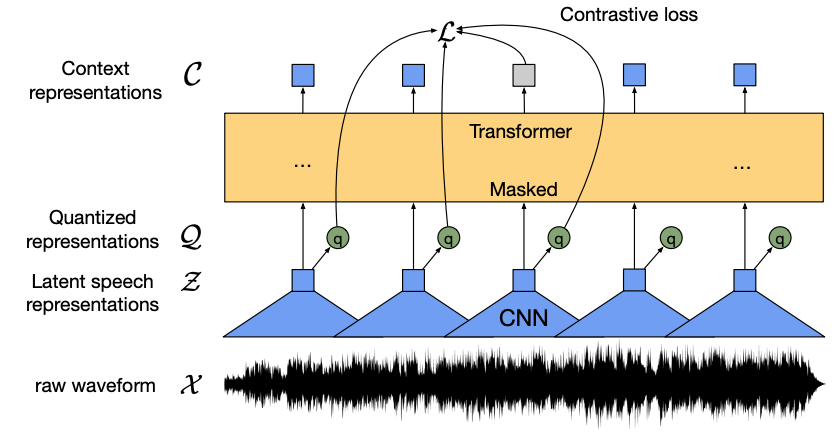}
    \caption{\label{wave2vec2.0} The model structure of wav2vec 2.0, from \newcite{conneau2020unsupervised}. }
\end{centering}
\end{figure*}

 Wav2vec2.0-XLSR-53 by Facebook builds on wav2vec 2.0 \cite{NEURIPS202092d1e1eb}, a model pre-trained on unlabeled raw waveform to learn speech representations and fine-tuned on labeled data with words or phonemes. The model structure of wav2vec 2.0 is shown in Figure \ref{wave2vec2.0}, consisting of three modules, namely Feature Encoder, contextual representations with Transformers \cite{NIPS2017_3f5ee243}, and Quantization. The input raw audio is first passed to blocks of Convolutional Neural Networks  to extract latent speech representations with regards to time steps. The latent representations are then fed into both the Transformer with a portion being masked and the quantization module to learn the best matching phonemes from a codebook. During the training stage, the model tries to minimize the difference between the contextual representation and the quantized representation given a latent representation, which is also known as contrastive learning. 
 
 Wav2vec2.0-XLSR-53 extends wav2vec 2.0 by pre-training it on 53 languages with shared quantization module which is able to produce multilingual quantized speech units. Because this model only requires raw unlabeled speech in multiple languages for pre-training and a ultra-small amount of data (1-100h) for fine-tuning to achieve state-of-the-art performance, it makes possible for low-resourced languages to use large pre-trained models like text processing. 
 
 Because Swahili is not on the supported language list of wav2vec2.0-XLSR-53, we use the wav2vec2.0-XLSR-53 model\footnote{\url{https://huggingface.co/alokmatta/wav2vec2-large-xlsr-53-sw}} fine-tuned on three Swahili speech datasets: ALFFA (African Languages in the Field: speech Fundamentals and Automation) \cite{gelas:hal-00954048}, Gamayun\footnote{\url{https://gamayun.translatorswb.org/download/gamayun-5k-english-swahili/}}, and IWSLT\footnote{\url{https://iwslt.org/2021/low-resource}}. ALFFA contains about 10 hours of broadcast news, Gamayun contains 5,000 conversational sentences\footnote{Per documentation of the fine-tuned model, although this is a text dataset and the author might link the wrong one. The audio dataset hosted by Gamayun has around 11 hours of audio. }, and IWSLT also contains 5,000 conversational sentences in the training split.  
\subsubsection{Google Cloud Speech-to-Text}
The Speech-to-Text API by Google Cloud is first released in 2017. As of 2020, it supports 71 languages (127 in total locales) with a variety of features including automatic punctuation, diarization, spoken emojis, etc. and multiple models including the default, command and search that is optimized for short audio commands, phone calls and video calls, etc. However, Google does not open source this API, nor mention in the documentation what datasets and models are used in the service. For standard models, each user can freely transcribe 60 minutes of audios, and after that \$0.006 is charged per 15 seconds. Google Cloud also offers a free trial of \$300 credits, which is sufficient for this course project. There are Kenyan and Tanzanian Swahili provided in the API, and both are tested. 
\subsection{Machine Translation (MT)}
The machine translation model M2M100 is introduce by \newcite{fan2021beyond}. Unlike other English-centric multilingual  machine translation models that only translate between English and target languages, M2M100 allows translation between any pair of 100 languages, amounting to 9,900 directions. This is achieved by automatically constructing a large-scale multilingual parallel dataset for 100 languages with 7.5B sentences in total using a novel data mining strategy. Considering the size of training corpus, common machine translation models like Transformer would significantly underfit. To tackle this issue, they leverage several scaling strategies such as mixture-of-experts and end up with Transformer models with a size of 15.4B parameters. 
\section{Results}\label{sec-results}
\subsection{ASR}
We report the Character Error Rate (CER) and Word Error Rate (WER) of three ASR models on the valid split of IWSLT Swahili dataset in Table \ref{tab:ASR}. Given the capacity of wav2vec2.0-XLSR-53, we believe that the model might not be configured correctly during the fine-tuning stage, leading to abnormally low accuracy. If time and computing resources allowed, we could have fine-tuned the model by ourselves to analyze its performance. Overall, Google Cloud Speech on Kenyan Swahili achieves the highest scores, with a CER of 38.74 and a WER of 56.27. 
\begin{table}[!t]
\begin{center}
\begin{tabular}{c|cc}
 \hline 
 \textbf{Model} & \textbf{CER} & \textbf{WER} \\ 
 \hline
 wav2vec2-large-xlsr-53-sw & 81.50 & 99.77 \\
 Google Cloud Speech (sw-TZ) & 38.73 & 56.26 \\
 Google Cloud Speech (sw-KE) & \textbf{38.74} & \textbf{56.27} \\
 \hline
\end{tabular}
\end{center}
\caption{\label{tab:ASR} Character Error Rate and Word Error Rate of Swahili speech to text transcription using three ASR models: wav2vec2.0-xlsr-53 fine-tuned on Swahili, Google Cloud Speech-to-Text in Tanzanian Swahili, and Google Cloud Speech-to-Text in Kenyan Swahili. 
}
\end{table}
\subsection{MT}
The machine translation model is evaluated on the golden transcriptions of Swahili speech data in the valid split of IWSLT. The BLEU \cite{papineni-etal-2002-bleu} score is reported in Table \ref{tab:MT}, which is satisfying especially considering the amount of Swahili data available. 
\begin{table}[!t]
\begin{center}
\begin{tabular}{c|c}
 \hline 
 \textbf{Model} & \textbf{BLEU} \\ 
 \hline
 m2m100 & 20.61 \\
 \hline
\end{tabular}
\end{center}
\caption{\label{tab:MT} BLEU score of M2M100 on Swahili to English translation. 
}
\end{table}
\subsection{Speech Translation}
Finally, we connect the ASR model and the MT model together to create a cascaded Speech Translation system and report their performance measured by BLEU in Table \ref{tab:ST}. Notice that although Google Cloud ASR on Kenyan Swahili outperforms that on Tanzanian Swahili, the cascaded system with Tanzanian Swahili ASR receives a slightly higher score. 
\begin{table}[!t]
\begin{center}
\begin{tabularx}{\columnwidth}{Xc|ccc}
 \hline 
 \textbf{ASR} & \textbf{NMT} & \textbf{BLEU} \\ 
 \hline
 wav2vec2-large-xlsr-53-sw & m2m100 & 0 \\
 Google Cloud Speech (sw-TZ) & m2m100 & \textbf{7.38} \\
 Google Cloud Speech (sw-KE) & m2m100 & 7.37 \\
 \hline
\end{tabularx}
\end{center}
\caption{\label{tab:ST} BLEU score of cascaded speech translation systems. 
}
\end{table}

To better understand the translation quality, we take some samples from the valid set and presents their translations. Table \ref{tab:qual} shows English translation by Google Cloud Speech-to-Text and M2M100. We highlight that most of the transcriptions by Tanzanian Swahili model and Kenyan Swahili are the same, and even for those that are different there are no significant variance in the actual meaning. However, the machine translation model M2M100 is unable to identify medical terms such as \textit{influenza}, \textit{flu}, and \textit{runny nose} appeared in the valid set. We also notice that for some recordings the ASR models can transcribe nearly perfectly, but for other speech data, models cannot capture what is being said in the audio at all, and in this case they often have entirely different transcription for the same sentence spoken by male and female speakers. 

\begin{table*}[!t]
\begin{center}
\begin{tabularx}{\textwidth}{l|X}
 \hline 
 \textbf{Source} & \textbf{Translation} \\ 
 \hline
 en (gold) & \textit{They also looked at the dynamics of the spread of \textbf{influenza} in France during French school holidays and noted that cases of \textbf{flu} dropped when schools closed and re-emerged when they re-opened.
}\\
 en (gold sw) & \textit{They also looked at the \textbf{flooding} movement in France during French school holidays and found that \textbf{flooding} visas dropped when schools were closed and opened again when schools were opened.
}\\
 en (swa-KE) & \textit{They also looked at the \textbf{flooding} movement in France during the French school holidays and found that \textbf{flooding} visas existed while schools were closed and opened again when schools were opened.}\\
 en (swa-TZ) & \textit{They also looked at the movements of the spread of the \textbf{flood} in France during the French school holidays and found how the \textbf{flood} visas were when schools were closed and opened again when schools were opened.
}\\
 \hline
 en (gold) & \textit{and are you having a \textbf{runny nose}?}\\
 en (gold sw) & \textit{Do you have a \textbf{fist}?}\\
 en (clip \#1) & \textit{Nicaragua has no}\\
 en (clip \#2) & \textit{The Law and the Law}\\
 \hline
\end{tabularx}
\end{center}
\caption{\label{tab:qual}Examples from the IWSLT valid set. \textbf{en (gold)} refers to golden English translation. \textbf{en (gold sw)} refers to English translation on the golden transcription Swahili text. Kenyan Swahili ASR model and Tanzanian ASR model lead to different English translation in the first example. In the second example, both models have the same transcription. \textbf{en (clip \#1)} and \textbf{en (clip \#2)} are two same sentences said by a male speaker and a female speaker. }
\end{table*}

 

\section{Discussions}

\subsection{Phonological Features of Swahili}

The performance of the speech translation systems we analyzed, especially their ASR components, may be limited by the phonological features of Swahili. As illustrated in Table \ref{tab-stops-swahili}, Swahili has voiced implosive stops and prenasalized stops, apart from the voiceless plain and voiceless aspirated pairs, in its consonant inventory \citep{contini-morava-swahili}. The 4-way distinction in stops is not usual for world languages, and we suspect that this could have confused the Swahili ASR model. 

\begin{table}[!t]
\begin{center}
\begin{tabularx}{\columnwidth}{Xcccc}
 \hline
  & \textbf{Bilabial} & \textbf{Alveolar} & \textbf{Velar} \\ 
 \hline\hline
 Voiceless unaspirated & \textipa{p} & \textipa{t} & \textipa{k}\\
 Voiceless aspirated & \textipa{p\super h} & \textipa{t\super h} & \textipa{k\super h}\\
 Voiced implosive & \textipa{\!b} & \textipa{\!d} & \textipa{\!g}\\
 Voiced prenasalized & \textipa{\textsuperscript{m}b} & \textipa{\textsuperscript{n}d} & \textipa{\textsuperscript{\ng}g}\\
 \hline
\end{tabularx}
\end{center}
\caption{\label{tab-stops-swahili} Bilabial, alveolar and velar stops in Swahili, as in \citet{contini-morava-swahili}.
}
\end{table}

\subsection{Rationales for Adopting Cascaded Models}

While it seems plausible that an end-to-end model would perform better in the specific task as long as the IWSLT Swahili-to-English dataset is given, we choose to analyze cascaded models due to the fact that datasets and corpora like the IWSLT Swahili-to-English dataset are usually very rare for low-resource and endangered languages, and the reality is that current resources concerning low-resource languages are usually speech-to-text data in a single low-resource language, and parallel textual data between a low-resource language and a resource-rich language. 

Admittedly, an end-to-end model would theoretically result in state-of-the-art performances, but it would be very hard (even if the parallel speech-to-text translation data is only used for fine-tuning) to train a model with very few or even no parallel data consisting of the speech in the low-resource language and the text in another language. Unless the low-resource or endangered language has no written form or zero-shot approaches are mature, the end-to-end model would always have the defect that its data are rare. 

On the contrary, there are usually more resources for both speech recognition and machine translation, and an ASR model in a low-resource language can be combined with all kinds of MT models from this low-resource language to other languages to perform speech translation to many languages. 

\subsection{Possible Applications to Language Documentation}

According to the results in Section \ref{sec-results}, the speech translation systems we investigated do not give translations that are good enough for the purpose of language documentation, which echoes the fact that speech translation is seldom used in real cases to document low-resource or endangered languages. Nevertheless, we suggest that the Google Cloud Speech based systems can be used to generate rudimentary texts in the target language, and human translators will have to revise the translated texts instead of translating the whole speech data from scratch. This approach would be able to save time for human translators even though the speech translation system has some limitations. 

\subsection{Challenges}
In this project, we face several challenges. First, it is hard to decide which task and language we want to work on, and what models we would use, especially given that speech translation requires parallel data. Professor Levow helped a lot in giving us some pointers to datasets and models, and we finally made the decision. Second is implementation of an end-to-end system. Although \newcite{wang-etal-2020-fairseq} proposes the RNN-based and Transformer-based end-to-end speech-to-text translation frameworks and open-sources it\footnote{\url{https://github.com/facebookresearch/fairseq/tree/main/examples/speech\_to\_text}}, it does not provide a fine-tuning option to checkpoints, not to mention the implementation has a  strong coupling with other \texttt{fairseq} modules. After working on it for weeks, we decide to only build the cascaded system with ASR and MT. In addition, cooperation across different time zones is challenging, as three of us are in three time zones. We have to meet at some weird timings, mostly midnight for some time zones and early morning for other time zones. 

\section{Conclusion}
In this study, we investigate the effectiveness of cascaded speech translation systems using existing ASR and MT models, with a specific focus on Swahili-English speech-to-text translation. We obtain reasonable but slightly unsatisfying results that reflect both the strong points and the shortcomings of the cascaded system, and discuss the possible reasons that account for the results, the rationales behind our cascaded systems, as well as their possible applications. 



It is noteworthy that there remain certain transcription discrepancies among the ASR models despite their decent performance in some audio recognition. This may be the reason why our BLEU scores are fairly close, but not the same, on the cascaded systems using Google Cloud Speech (sw-TZ) and Google Cloud Speech (sw-
KE) models. The former model obtained the highest BLEU score of 7.38, and the latter of 7.37. 

While the cascaded systems show their defects in terms of their performances on the IWSLT dataset, we consider our project to be relatively satisfying in that this study successfully reveals both the benefits and the potential problems of the cascaded systems, and how such systems are compatible with the processing of low-resource and endangered languages.

\bibliography{custom}
\bibliographystyle{acl_natbib}




\end{document}